\documentclass[10pt,twocolumn,letterpaper]{article}

\usepackage[pagenumbers]{cvpr} 

\usepackage{cuted} 

\usepackage{currfile} 

\usepackage{caption} 
\definecolor{cvprblue}{rgb}{0.21,0.49,0.74}
\usepackage[pagebackref,breaklinks,colorlinks,allcolors=cvprblue]{hyperref}

\usepackage{amsmath,amsfonts,bm}

\def\eqref#1{equation~\ref{#1}}

\def\1{\bm{1}}

\DeclareMathAlphabet{\mathsfit}{\encodingdefault}{\sfdefault}{m}{sl}
\SetMathAlphabet{\mathsfit}{bold}{\encodingdefault}{\sfdefault}{bx}{n}

\usepackage{booktabs}
\usepackage{multirow}
\usepackage{xcolor}
\usepackage{tikz}
\usetikzlibrary{tikzmark}
\definecolor{fscol}{RGB}{222,235,247}   
\definecolor{btcol}{RGB}{253,231,215}   

\usepackage{capt-of} 
\usepackage{comment}
\usepackage{wrapfig}

\usepackage[most]{tcolorbox}
\newtcolorbox[auto counter]{promptbox}[2][]{%
  breakable, enhanced, colback=gray!5, colframe=gray!60,
  fonttitle=\small\bfseries, fontupper=\small\ttfamily,
  title={Prompt~\thetcbcounter: #2}, #1}

\usepackage{algorithm}
\usepackage{algpseudocode}
\usepackage{comment}

\newcommand{\methodname}{FaB-Fly}

\newlength{\dltw}
\newcommand{\dlt}[1]{\makebox[\dltw][l]{\textsubscript{\textcolor{red}{#1}}}}
\newcommand{\dltp}[1]{\makebox[\dltw][l]{\textsubscript{\textcolor{blue}{#1}}}}
\newcommand{\nodlt}{\makebox[\dltw][l]{}}
\newcommand{\hd}[1]{\multicolumn{1}{c}{#1}}
\newcommand{\dltz}[1]{\makebox[\dltw][l]{\textsubscript{\textcolor{gray}{#1}}}}

\def\confName{CVPR}
\def\confYear{2027}

\title{\methodname{}: Foresight and Backtracking for \\ Aerial Vision-and-Language Navigation}

\author{
Masanari Oi\textsuperscript{1}\quad
Taiki Miyanishi\textsuperscript{2}\quad
Nakamasa Inoue\textsuperscript{1}\quad
Daisuke Oba\textsuperscript{1}\quad
Naoaki Okazaki\textsuperscript{1,3,4}\\[0.6em]
{\normalsize
\textsuperscript{1}Institute of Science Tokyo\quad
\textsuperscript{2}The University of Tokyo\quad
\textsuperscript{3}NII LLMC\quad
\textsuperscript{4}AIST}\\
{\tt\small masanari.oi@nlp.comp.isct.ac.jp}
}

\begin{document}
\maketitle

\begin{abstract}
In aerial vision-and-language navigation, an unmanned aerial vehicle (UAV) follows natural-language instructions specifying landmarks and movement relative to them.
Recent memory-based hierarchical approaches retrieve candidate landmark locations from memory and use a planner to select successive targets.
However, several locations may match the same landmark description, so the planner must assess whether flying to each candidate would satisfy the instruction.
If the UAV moves on after arrival without checking whether its flight followed the instruction, an incorrect choice can lead to further navigation errors.
We propose \methodname{}, a zero-shot hierarchical navigation framework that uses Foresight to select targets and Backtracking to recover from incorrect target choices.
Foresight uses a video world model to generate a flight video for each candidate, based on the current observation and a candidate-specific movement instruction.
A multimodal large language model compares the predicted videos against the corresponding part of the navigation instruction to select the target.
After execution, Backtracking evaluates the observed flight against the same part of the instruction.
If the observed flight does not match that part, the UAV returns to the previous decision point and retries with another candidate.
Experiments on AerialVLN-S and AerialVLN-Fine show that \methodname{} outperforms baseline methods in success rate.
Further analyses confirm the effectiveness of both Foresight and Backtracking, and show a favorable trade-off between performance and computation time.
\end{abstract}

\section{Introduction}
Aerial Vision-and-Language Navigation (Aerial VLN) requires an unmanned aerial vehicle (UAV) to follow natural-language instructions through a three-dimensional environment~\citep{liu2023aerialvln,wang2025traveluav}.
These instructions specify both the landmarks to reach and how to move relative to them, as in ``Fly to the red corner building beyond the bridge. Then go to the building with a rounded top.''
Here, the movement serves not only as a route to follow but also as a cue for identifying the intended landmark.

\begin{figure*}[t]
\centering
\includegraphics[width=\linewidth]{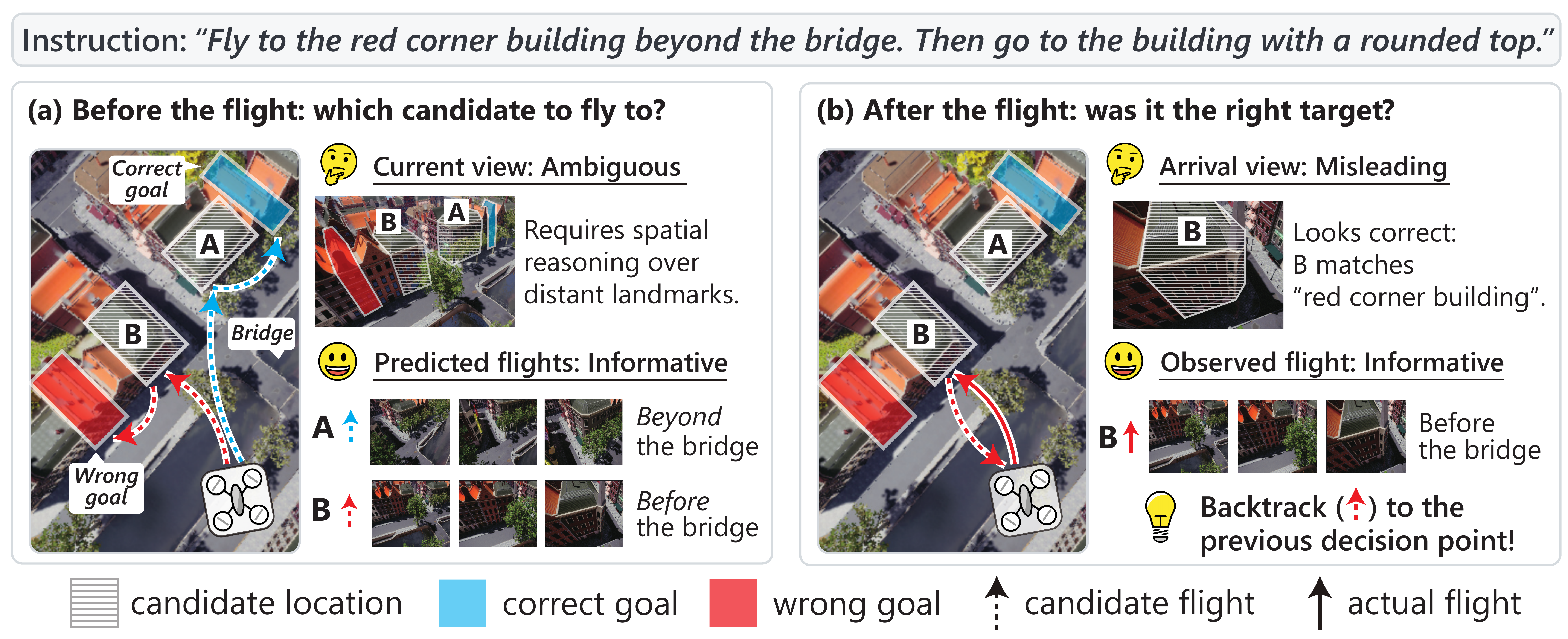}
\caption{\textbf{Two challenges in hierarchical Aerial VLN.}
Both candidates A and B match the landmark description ``red corner building'', but only A is correct; choosing B leads the UAV to the wrong goal.
(a)~Before the flight, the current view alone leaves it ambiguous which candidate lies beyond the bridge, whereas predicted flights make it evident.
(b)~If B is mistakenly chosen, the arrival view at B still looks correct, whereas the observed flight reveals the error, indicating that the UAV should backtrack to the previous decision point.}
\label{fig:teaser}
\end{figure*}

Recent hierarchical approaches to Aerial VLN separate subgoal planning (i.e., where to fly) from low-level action generation (i.e., how to fly)~\citep{zhang2025citynavagent,ning2026lookasidevln,shao2026finecognav}.
To plan beyond the current view, some of these approaches store observed landmarks and their locations in a landmark memory and retrieve locations that match the landmark descriptions in the instruction as candidate targets~\citep{zhang2025citynavagent,ning2026lookasidevln}.
However, this design faces two challenges (Figure~\ref{fig:teaser}).
First, a landmark description alone does not determine where to fly: several locations may match the same description, and the planner must select the one reached by the instructed movement.
For example, the memory may contain several red corner buildings, but only one of them lies beyond the bridge.
Second, an incorrect choice propagates to subsequent navigation and can go unnoticed, because the following instructions may still be executable from the wrong location.
For example, after reaching the wrong red corner building, the UAV may find another building with a rounded top nearby and fly toward it, missing the intended goal.

Addressing the first challenge requires assessing candidate flights before selecting a target (Figure~\ref{fig:teaser}(a)).
Whether a flight satisfies the instructed movement depends on the path the UAV would take and what it would pass, which cannot be observed when the target is selected.
Existing approaches make this judgment from spatial representations that encode where landmarks lie relative to one another, such as top-down semantic maps~\citep{gao2025stmr}, topological memory~\citep{zhang2025citynavagent}, and scene graphs~\citep{xu2025geonav}.
More recently, LookasideVLN~\citep{ning2026lookasidevln} uses a multimodal large language model (MLLM) as a planner to select target locations, focusing on whether the direction toward each candidate matches the instruction.
These approaches indicate where each candidate lies but leave the planner to implicitly infer the path through spatial reasoning over distant landmarks.
This motivates selecting the target by explicitly predicting the flight to each candidate, which recent video world models make feasible without task-specific training.

Addressing the second challenge requires assessing the completed flight to determine whether recovery is needed (Figure~\ref{fig:teaser}(b)).
Flight prediction can still be inaccurate for distant or unobserved regions.
As a result, the UAV may reach the selected location without following the current instruction segment (i.e., the part of the instruction for the current target), although its predicted flight appeared to follow it.
Most existing hierarchical approaches move on to the next target upon arrival~\citep{zhang2025citynavagent,ning2026lookasidevln}.
FineCog-Nav~\citep{shao2026finecognav} additionally checks subgoal completion before moving on, based mainly on observations around arrival.
However, such arrival-based checks alone may not reveal a wrong choice, since a wrong location that matches the landmark description can look correct on arrival.
This motivates assessing the observed flight against the current instruction segment to decide whether to accept the selected target or retry the segment with another candidate.

\begin{figure*}[!t]
  \centering
  \includegraphics[width=\linewidth]{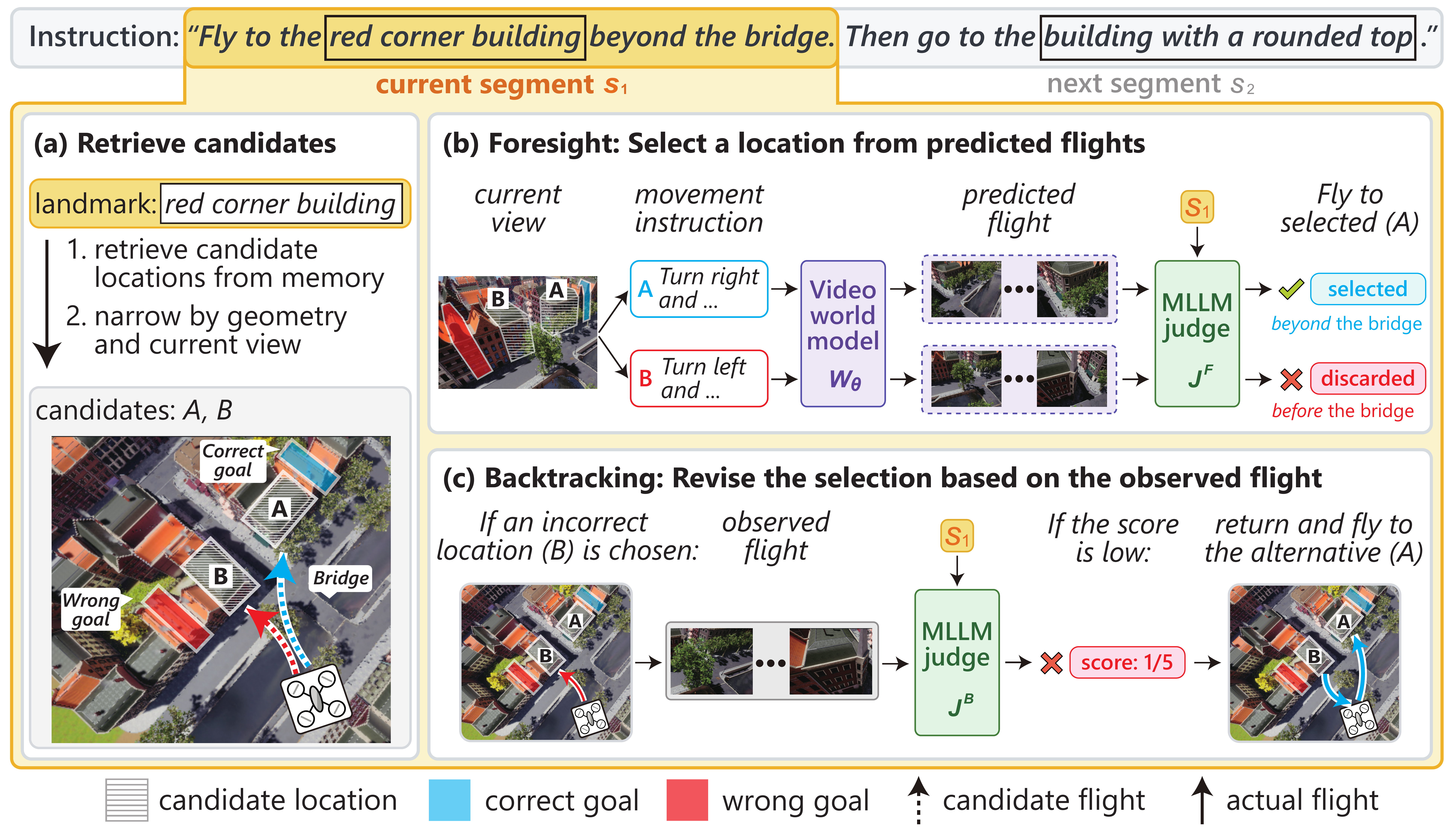}
  \caption{\textbf{Overview of \methodname{}.}
  (a)~\methodname{} first retrieves candidate locations for the landmark in the current segment from the landmark memory and narrows them down using route geometry and the current view.
  (b)~\textit{Foresight} predicts the flight to each candidate with a video world model, and an MLLM judge selects the candidate whose predicted flight best matches the current segment.
  (c)~\textit{Backtracking} evaluates the observed flight against the current segment; if the match is poor, the UAV returns to the previous decision point and flies to the other candidate so that it can still reach the correct goal.}
    \label{fig:method}
\end{figure*}

In this work, we propose \methodname{}, a hierarchical navigation framework that combines \textit{Foresight} for target selection with \textit{Backtracking} for recovery (Figure~\ref{fig:method}).
The key idea is to assess flights, rather than only candidate locations or arrival views, against the current instruction segment both before and after execution: predicted flights guide target selection, and the observed flight determines whether to retry the segment.
Foresight uses a video world model to predict flights to candidate targets, which are retrieved from a landmark memory as in prior hierarchical approaches.
An MLLM judge then compares the predicted videos against the current instruction segment to select the target, and a low-level controller flies toward it.
After the flight for a segment, Backtracking scores the observed flight against the same segment.
If the score falls below a threshold, the UAV returns to the previous decision point (i.e., where it started the current segment) and tries another candidate before advancing to the next segment.

We evaluate \methodname{} on AerialVLN-S~\citep{liu2023aerialvln} and AerialVLN-Fine~\citep{shao2026finecognav}, measuring navigation success and adherence to the instructed route.
Results show that \methodname{} achieves the highest navigation success rate among all compared methods on both benchmarks.
An ablation study shows that Foresight and Backtracking both contribute to the overall performance.
Further analyses show that flight videos, rather than static views, are key to both judges, and that \methodname{} offers a better trade-off between cost and performance than visiting every candidate.

Our contributions are summarized as follows:
\begin{itemize}
  \item We introduce \methodname{}, a zero-shot hierarchical framework for Aerial VLN that assesses flights against the current instruction segment both before and after execution.
  \item We propose \textit{Foresight}, which predicts flights to candidate locations with a video world model conditioned on candidate-specific movement instructions, and selects the target whose predicted flight best matches the instruction segment.
  \item We propose \textit{Backtracking}, which evaluates the observed flight against the instruction segment and, when the flight is inconsistent, returns the UAV to the previous decision point to retry with an alternative candidate.
  \item Experiments on AerialVLN-S and AerialVLN-Fine show that \methodname{} outperforms baselines in success rate, that Foresight and Backtracking both contribute to the performance, and that \methodname{} offers a better cost--performance trade-off than exhaustively visiting every candidate.
\end{itemize}

\section{Related Work}
\label{sec:related_work}

\paragraph{Aerial Vision-and-Language Navigation.}
Aerial VLN benchmarks cover instruction following in three-dimensional environments~\citep{liu2023aerialvln,wang2025traveluav,gao2026openfly}.
CityNav studies navigation to destinations described through landmarks and geographic references~\citep{lee2025citynav}.
Landmark-based decomposition was explored in ground navigation~\citep{shah2023lmnav}, while aerial approaches use semantic maps~\citep{gao2025stmr} and hierarchical planning~\citep{zhang2025citynavagent,ning2026lookasidevln,shao2026finecognav} to connect instruction-level goals to executable movements.
Within hierarchical systems, memories store historical trajectories~\citep{zhang2025citynavagent}, associate landmark descriptions with candidate locations~\citep{ning2026lookasidevln}, or organize observations around subgoals and instruction segments~\citep{shao2026finecognav}.
\methodname{} retrieves candidates from a landmark memory constructed through a prior visual survey, and evaluates the flights to them, rather than only their locations, for both target selection and recovery.

\paragraph{Visual Lookahead for Navigation.}
Visual lookahead lets navigation agents evaluate possible movements by predicting their visual consequences, using learned dynamics, panoramic observations, semantic features, or latent states~\citep{wang2018lookbefore,koh2021pathdreamer,wang2023dreamwalker,wang2024lookahead,yao2025navmorph,huang2025vistav2,wang2026dreamnav}, or future spatial representations in Aerial VLN~\citep{liu2026airforesight}.
Recent work uses generative world models in three main ways.
Some couple prediction with action generation, jointly predicting future latent observations and actions for UAVs~\citep{zhao2026worldvln,zheng2026worldfly} and in other navigation settings~\citep{dong2026uniwm,mei2026navwm,azuma2026navwam}.
Others treat the predicted video as a plan to execute: ImagineUAV extracts poses from instruction-conditioned videos for kinodynamic planning~\citep{liu2026imagineuav}, and NavDreamer samples several videos for the same instruction, scores them with a VLM, and decodes waypoints from the best one~\citep{huang2026navdreamer}.
Still others rank candidate actions by their predicted views, as in navigation world models for image-goal navigation~\citep{bar2025navigationworldmodels} and ANWM, which is trained on UAV trajectories~\citep{zhang2025aerialworldmodel}.
In contrast, \methodname{} uses an off-the-shelf video world model, without aerial-specific training, to compare locations retrieved for the same landmark description, while a separate controller executes the flight.
Moreover, the video world model is conditioned on a candidate-specific movement instruction rather than on the instruction being evaluated, so that each prediction reflects where the candidate lies instead of depicting the instructed motion for every candidate.

\paragraph{Progress Monitoring and Navigation Recovery.}
In ground VLN, progress estimation guides search and backtracking to previously visited viewpoints~\citep{ma2019selfmonitoring,ma2019regretful,ke2019tactical}, and MLLM-based agents decide when to backtrack from their navigation history~\citep{shi2025smartway}.
Other agents assess completion using observation--action histories, expert discussions, or explicit object, location, and direction constraints~\citep{zhou2024navgpt,long2024discussnav,chen2025canav}.
In Aerial VLN, FineCog-Nav judges subgoal completion by combining observations, subgoal memory, and imagined scene descriptions~\citep{shao2026finecognav}, while other approaches revise action proposals before execution~\citep{li2026closervln} or replay failures during reinforcement learning~\citep{wang2026recoverfly}.
Recovery after execution is more demanding for UAVs, since an error may become evident only after a long flight in continuous three-dimensional space.
\methodname{} addresses this by evaluating the observed flight against the current instruction segment to decide whether to return and retry with another retrieved candidate.

\section{Method}
\label{sec:method}

We present \textbf{\methodname{}}, a hierarchical Aerial VLN framework that evaluates candidate flights against the current instruction segment both before and after execution (Figure~\ref{fig:method}).
For each instruction segment, a high-level planner selects a location to visit among candidates in the landmark memory, and a low-level controller flies the UAV to the selected location.
When candidate narrowing (Section~\ref{sec:navigation-framework}) leaves two candidates, \textit{Foresight} predicts the flight to each with a video world model and selects the one whose predicted flight better matches the instruction segment (Section~\ref{sec:foresight}).
After execution, \textit{Backtracking} evaluates the observed flight against the same segment and, if the match is poor, returns the UAV to the previous decision point and retries with the other candidate (Section~\ref{sec:backtracking}).
Algorithm~\ref{alg:method} summarizes the overall procedure.

\subsection{Problem Setup}
\label{sec:problem-setup}

We consider Aerial VLN, in which a UAV follows a natural-language instruction $x$ along the described route and stops at the described destination.
At each step during navigation, the UAV observes its current visual view $o$ and selects actions based on the given instruction $x$ and its navigation history.
Following prior approaches~\citep{zhang2025citynavagent,ning2026lookasidevln}, we assume access to a prior visual survey of the environment,
from which an instruction-independent landmark memory $\mathcal M=\{(d_n,g_n)\}_{n=1}^{N}$ is constructed, where $d_n$ and $g_n$ denote the description and estimated location of landmark $n$.

\begin{algorithm}[t]
\caption{Navigation with \methodname{}.}
\label{alg:method}
\begin{algorithmic}[1]
\State $(s_i,m_i,\mathcal C_i)_{i=1}^{K}\gets\textsc{GroundInstruction}(x,\mathcal M)$
\For{$i=1,\ldots,K$}
    \State $\mathcal C^{\ast}_i\gets\textsc{NarrowCandidates}(s_i,o,(m_j,\mathcal C_j)_{j=i}^{K})$
    \If{$\mathcal C^{\ast}_i=\{g\}$}
        \State \textsc{FlyTo}($g$)
    \Else
        \State $(g^{\mathrm F},\bar g)\gets\textsc{Foresight}(s_i,o,\mathcal C^{\ast}_i)$
        \State $V^{\mathrm{obs}}\gets\textsc{FlyTo}(g^{\mathrm F})$
        \If{$\textsc{Backtracking}(s_i,V^{\mathrm{obs}})$}
            \State \textsc{ReturnToDecisionPoint}()
            \State \textsc{FlyTo}($\bar g$)
        \EndIf
    \EndIf
\EndFor
\end{algorithmic}
\end{algorithm}

\subsection{Navigation Framework}
\label{sec:navigation-framework}

\methodname{} follows the instruction segment by segment, alternating between a high-level planner that decides where to fly and a low-level controller that decides how to fly there.
The instruction $x$ is first parsed by an MLLM into $K$ ordered segments $s_1,\ldots,s_K$, each associated with a landmark phrase $\ell_i$ and, when present, a motion phrase $m_i$ describing how to reach it.
For each segment $s_i$, memory entries whose landmark descriptions match $\ell_i$ are retrieved, and their locations form the candidate location set $\mathcal C_i$ (\textsc{GroundInstruction} in Alg.~\ref{alg:method}, line~1), which is then narrowed down before target selection.

\paragraph{Candidate narrowing.}
Not every candidate in $\mathcal C_i$ needs to be assessed by predicting or executing flights, as many can be ruled out with less costly cues.
Specifically, we narrow candidates using the route described by the remaining segments (\textit{geometric narrowing}) and the current observation (\textit{view-based narrowing}).

Geometric narrowing keeps candidates from which the remaining segments can be followed along a plausible route.
For each $g\in\mathcal C_i$, we form routes that continue through $\mathcal C_{i+1},\ldots,\mathcal C_K$ and rank them by a geometric cost based on travel distance and the turning directions given by the motion phrases $m_i,\ldots,m_K$.
Up to eight starting locations of the highest-ranked routes are kept.

View-based narrowing then uses an MLLM to score the remaining candidates based on $o$ and $s_i$, and removes those that can be ruled out from $o$.
If exactly one candidate remains, the UAV flies to it directly; if two or more remain, the two highest-scored ones are passed to Foresight and Backtracking.\footnote{If no candidate remains, the highest-scored one is selected. View-based narrowing is skipped when geometric narrowing leaves only one location.}
We denote the resulting set of one or two candidates by $\mathcal C^{\ast}_i$.

\paragraph{Low-level control.}
Given a target location selected by the high-level planner, an MLLM-based low-level controller iteratively generates navigation actions using the current observation, the instruction segment $s_i$, and the target's direction and distance relative to the UAV.
The observations collected during the flight form $V^{\mathrm{obs}}$, which Backtracking (Section~\ref{sec:backtracking}) uses to verify whether the executed flight followed $s_i$.

\subsection{Foresight: Selecting via Predicted Flights}
\label{sec:foresight}

Foresight selects the next target from the two remaining candidates $\mathcal C^{\ast}_i=\{g_1,g_2\}$ by comparing the flights predicted for them against the current instruction segment $s_i$.
The two narrowing stages assess candidates from landmark locations and the current observation, but cannot observe what the UAV would pass on the way.
For each $g\in\mathcal C^{\ast}_i$, we therefore use a video world model to predict the flight from the current observation to $g$, and an MLLM judge compares the two predicted flights against $s_i$.

\paragraph{Candidate flight prediction.}
For each candidate location $g\in\mathcal C^{\ast}_i$, we construct a candidate-specific movement instruction $u(g)$ from (i) its direction and distance relative to the current UAV pose and (ii) the description of its landmark in the memory.
The result is a short instruction such as ``slightly turn right and fly forward about 80\,m toward the blue stockroom.''

Given the current observation $o$ and $u(g)$, a video world model $W_{\theta}$ predicts the corresponding flight:
\begin{equation}
 \widehat V(g)\sim W_\theta(\cdot\mid o,u(g)).
 \label{eq:foresight-prediction}
\end{equation}
The resulting video represents what the UAV is expected to observe while flying to $g$.

\paragraph{Predicted flight comparison.}
A Foresight judge $J^{\mathrm F}$, implemented by an MLLM, compares the two predicted flights and selects the candidate whose predicted flight better matches $s_i$:
\begin{equation}
 g^{\mathrm F}=J^{\mathrm F}\bigl(s_i,\widehat V(g_1),\widehat V(g_2)\bigr)\in\{g_1,g_2\}.
 \label{eq:foresight-selection}
\end{equation}
The selected candidate $g^{\mathrm F}$ becomes the next target, and the other candidate, denoted $\bar g$, is retained as the alternative for Backtracking (Section~\ref{sec:backtracking}).
The low-level controller then flies the UAV to $g^{\mathrm F}$.

\paragraph{Why a candidate-specific instruction?}
The world model is conditioned on the candidate-specific movement instruction $u(g)$ rather than on $s_i$ itself: $u(g)$ specifies where to fly but does not reveal the instructed motion or spatial relations being evaluated.
If the world model were conditioned on $s_i$, it could depict the instructed motion (e.g., flying beyond the bridge) for both candidates regardless of where they lie, making the predictions uninformative for comparing them.
Conditioning on $u(g)$ instead makes each predicted flight depend on where the candidate lies, so that the comparison reflects which candidate's flight agrees with $s_i$.

\subsection{Backtracking: Verifying Observed Flights}
\label{sec:backtracking}
Since Foresight relies on predicted flights, which can be inaccurate for distant or unobserved regions, it may still select an incorrect target.
Backtracking therefore uses the observations $V^{\mathrm{obs}}$ obtained while actually flying to the selected target to verify whether the executed flight followed the instruction segment $s_i$, and retries with the other candidate if it did not.
Backtracking is applied only to segments in which Foresight is invoked.

\paragraph{Observed flight evaluation.}
A Backtracking judge $J^{\mathrm B}$, implemented by an MLLM, rates how well the observed flight $V^{\mathrm{obs}}$ matches the instruction segment $s_i$ on a five-point rubric:
\begin{equation}
 z^{\mathrm{obs}}=J^{\mathrm B}\bigl(s_i,V^{\mathrm{obs}}\bigr)\in\{1,\ldots,5\}.
 \label{eq:backtracking-score}
\end{equation}
When $z^{\mathrm{obs}}\geq\tau$, $g^{\mathrm F}$ is accepted and navigation proceeds to the next segment $s_{i+1}$; otherwise, the selection is revised as described below.
We set $\tau=3$ without tuning, so that only flights rated as clearly violating the segment (ratings of 1 or 2) trigger Backtracking.
 
\paragraph{Retry with the alternative candidate.}
If $z^{\mathrm{obs}}<\tau$, the UAV rejects $g^{\mathrm F}$, returns to the previous decision point, and flies to the alternative candidate $\bar g$ retained by Foresight, without generating new predicted flights.
Since $\mathcal C^{\ast}_i$ contains two candidates, at most one retry occurs per segment; after flying to $\bar g$, the UAV proceeds to the next segment without another Backtracking evaluation.

\begin{table*}[t]
  \caption{Overall performance comparison on AerialVLN-S. \textbf{Bold} and \underline{underline} indicate the first and second best results.}
  \label{tab:main-results}
  \begin{center}
  \small
  \setlength{\tabcolsep}{3.5pt}
    \begin{tabular}{@{}lllrrrrrrrr@{}}
      \toprule
      & & & \multicolumn{4}{c}{Val-Seen} & \multicolumn{4}{c}{Val-Unseen} \\
      \cmidrule(lr){4-7}\cmidrule(lr){8-11}
      \multicolumn{2}{l}{Category} & Method
        & SR $\uparrow$ & OSR $\uparrow$ & sDTW $\uparrow$ & NE $\downarrow$
        & SR $\uparrow$ & OSR $\uparrow$ & sDTW $\uparrow$ & NE $\downarrow$ \\
      \midrule
      \multicolumn{2}{l}{\multirow{2}{*}{Statistical}}
        & Random & 0.0 & 0.0 & 0.0 & 109.6 & 0.0 & 0.0 & 0.0 & 149.7 \\
      \multicolumn{2}{l}{}
        & Action Sampling & 0.9 & 5.7 & 0.3 & 213.8 & 0.2 & 1.1 & 0.1 & 237.6 \\
      \midrule
      \multicolumn{2}{l}{\multirow{3}{*}{Learning-Based}}
        & Seq2Seq & 4.8 & 19.8 & 1.6 & 146.0 & 2.3 & 11.7 & 0.7 & 218.9 \\
      \multicolumn{2}{l}{}
        & CMA & 3.0 & 23.2 & 0.6 & 121.0 & 3.2 & 16.0 & 1.1 & 172.1 \\
      \multicolumn{2}{l}{}
        & LAG & 7.2 & 15.7 & 2.4 & 90.2 & 5.1 & 10.5 & 1.4 & 127.9 \\
      \midrule
      \multirow{6}{*}{Zero-Shot}
        & \multirow{2}{*}{Indoor} & NavGPT & 0.0 & 0.0 & 0.0 & 163.5 & 0.0 & 0.0 & 0.0 & \underline{82.1} \\
        & & MapGPT & 2.1 & 4.7 & 0.8 & 124.9 & 0.0 & 0.0 & 0.0 & 107.0 \\
      \cmidrule(lr){2-11}
        & \multirow{4}{*}{Aerial} & STMR & 12.6 & \underline{31.6} & -- & 96.3 & 10.8 & 23.0 & -- & 119.5 \\
        & & CityNavAgent & 13.9 & 30.2 & 5.1 & \underline{80.8} & 11.7 & \underline{35.2} & \textbf{5.0} & \textbf{60.2} \\
        & & LookasideVLN & \underline{14.7} & 31.2 & \underline{5.4} & \textbf{77.1} & \underline{12.6} & \textbf{36.0} & 3.6 & 100.9 \\
        & & \methodname{} (Ours) & \textbf{19.2} & \textbf{32.1} & \textbf{7.2} & 91.7 & \textbf{13.2} & 24.3 & \underline{4.2} & 85.4 \\
      \bottomrule
    \end{tabular}
  \end{center}
\end{table*}

\begin{table}[!t]
    \centering
    \caption{Overall performance comparison on AerialVLN-Fine. \textbf{Bold} and \underline{underline} indicate the first and second best results.}
    \label{tab:fine}
    \begin{center}
    \small
    \setlength{\tabcolsep}{3.5pt}
    \begin{tabular*}{\linewidth}{@{\extracolsep{\fill}}lrrrr@{}}
      \toprule
      Method
      & SR $\uparrow$
      & OSR $\uparrow$
      & nDTW $\uparrow$
      & NE $\downarrow$ \\
      \midrule
      NavGPT & 0.3 & 0.7 & \underline{15.9} & 110.9 \\
      FineCog-Nav & 8.0 & 9.0 & \textbf{22.5} & \textbf{91.4} \\
      LookasideVLN & \underline{13.0} & \textbf{51.3} & 4.8 & 106.2 \\
      \methodname{} (Ours) & \textbf{16.7} & \underline{39.7} & 11.0 & \underline{98.9} \\
      \bottomrule
    \end{tabular*}
    \end{center}
\end{table}

\section{Experiments}
\label{sec:experiment}

\subsection{Experimental Setup}
\label{sec:settings}

\paragraph{Evaluation settings.}
We evaluate \methodname{} on the val-seen and val-unseen splits of AerialVLN-S~\citep{liu2023aerialvln} and on AerialVLN-Fine~\citep{shao2026finecognav}, which refines the instruction annotations of AerialVLN.
We report Success Rate (SR) and Oracle Success Rate (OSR), which measure whether the UAV stops near the goal and whether it passes near the goal at any point, respectively, and Navigation Error (NE), the distance between the stopping point and the goal.
To measure how closely the executed trajectory follows the reference trajectory, we additionally report sDTW on AerialVLN-S and nDTW on AerialVLN-Fine, following \citet{ning2026lookasidevln} and \citet{shao2026finecognav}, respectively; sDTW counts only successful episodes.
Return flights made by Backtracking are included in all trajectory-based metrics.
All analyses in Section~\ref{sec:analysis} are conducted on AerialVLN-Fine.

\paragraph{Baselines.}
We compare \methodname{} with baselines from three categories.
\textit{Statistical} baselines select actions at random or by sampling from the action distribution of the training split~\citep{liu2023aerialvln}.
\textit{Learning-based} baselines are trained on the AerialVLN-S training split~\citep{anderson2018vln,krantz2020beyond,liu2023aerialvln}.
\textit{Zero-shot} baselines use LLMs or MLLMs without task-specific training, including methods designed for indoor VLN~\citep{zhou2024navgpt,chen2024mapgpt} and for Aerial VLN~\citep{gao2025stmr,zhang2025citynavagent,shao2026finecognav,ning2026lookasidevln}; \methodname{} also falls into this category.
Among them, CityNavAgent, LookasideVLN, and \methodname{} use prior environmental data (i.e., a landmark memory).
Baseline results on AerialVLN-S are taken from \citet{ning2026lookasidevln}, and those on AerialVLN-Fine from \citet{shao2026finecognav}, except for LookasideVLN, which we reimplement following the original paper.
    
\paragraph{Implementation details.}
We use Gemini 3.1 Pro~\citep{gemini31pro2026} for view-based narrowing and as the Foresight and Backtracking judges, Wan-3.0-Prime~\citep{wan2025} as the video world model, and Qwen 3.8 27B~\citep{qwen3} for landmark description, instruction grounding, and low-level control.
Following~\citet{ning2026lookasidevln}, we construct the landmark memory from images along trajectories sampled from the training split for val-seen, and from images captured across each scene for val-unseen and AerialVLN-Fine.
Each predicted flight video lasts 4--8\,s depending on the distance and turning angle to the candidate.

\subsection{Main Results}
\label{sec:main-results}

\paragraph{Results on AerialVLN-S.}
Table~\ref{tab:main-results} compares \methodname{} with existing methods on AerialVLN-S.
\methodname{} achieves the highest SR on both val-seen and val-unseen, improving it by 4.5 and 0.6 points, respectively, over LookasideVLN, the strongest baseline, which also retrieves candidate locations from a landmark memory.
On val-seen, it also achieves the highest OSR and sDTW.
On val-unseen, its OSR is lower than those of LookasideVLN and CityNavAgent, but it achieves a higher SR and a lower NE than LookasideVLN, suggesting that \methodname{} more often stops at the goal once it reaches its vicinity rather than merely passing near it.

\paragraph{Results on AerialVLN-Fine.}
As shown in Table~\ref{tab:fine}, \methodname{} also achieves the highest SR on AerialVLN-Fine, improving it by 3.7 points over LookasideVLN.
It achieves the second-best OSR and NE.
LookasideVLN achieves the highest OSR but a much lower nDTW (4.8), suggesting that it often passes near the goal without following the instructed route.
The nDTW of \methodname{} is lower than those of FineCog-Nav and NavGPT, likely because the low-level controller flies directly toward each selected location rather than tracing the finer shape of the reference path.

\begin{table}[!t]
    \caption{Ablation of \methodname{}'s components, Foresight (FS) and Backtracking (BT). \textit{w/o FS} flies to the top-ranked candidate of view-based narrowing instead of using predicted flights, \textit{w/o BT} accepts each selection without evaluating the observed flight, and \textit{w/o Both} removes both. Red subscripts denote differences from \methodname{}.}
    \label{tab:ablation-components}
    \begin{center}
    \small
    \setlength{\tabcolsep}{2.5pt}
    \begin{tabular*}{\linewidth}{@{\extracolsep{\fill}}lrrrr@{}}
      \toprule
      Method & \hd{SR $\uparrow$} & \hd{OSR $\uparrow$} & \hd{nDTW $\uparrow$} & \hd{NE $\downarrow$} \\
      \midrule
      w/o Both         & 14.3\dlt{$-$2.4} & 33.9\dlt{$-$5.8} & 10.6\dlt{$-$0.4} & 100.9\dlt{+2.0} \\
      w/o FS    & 15.7\dlt{$-$1.0} & 35.9\dlt{$-$3.8} &  9.8\dlt{$-$1.2} & 101.1\dlt{+2.2} \\
      w/o BT & 16.3\dlt{$-$0.4} & 39.6\dlt{$-$0.1} & 10.8\dlt{$-$0.2} & 102.2\dlt{+3.3} \\
      \midrule
      \methodname{}    & \textbf{16.7}\nodlt & \textbf{39.7}\nodlt & \textbf{11.0}\nodlt & \textbf{98.9}\nodlt \\
      \bottomrule
    \end{tabular*}
    \end{center}
\end{table}

\subsection{Analysis}
\label{sec:analysis}

\begin{figure}[!t]
  \centering
  \includegraphics[width=\linewidth]{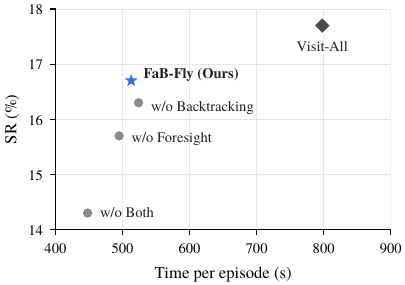}
  \caption{Success rate versus computation time per episode. \methodname{} achieves most of the SR gain of an exhaustive strategy that visits every candidate (\textit{Visit-All}) at a fraction of its cost. Compared with the ablated variants, \methodname{} also achieves higher SR at a similar cost and is even faster than \textit{w/o Backtracking}.}
  \label{fig:cost}
\end{figure}

\paragraph{Effect of Foresight and Backtracking.}
Table~\ref{tab:ablation-components} reports the results of removing Foresight (\textit{w/o FS}), Backtracking (\textit{w/o BT}), or both (\textit{w/o Both}).
\methodname{} achieves the best results on all metrics, and the two components contribute in different ways.
Removing Foresight causes larger drops in SR ($-$1.0), OSR ($-$3.8), and nDTW ($-$1.2) than \textit{w/o BT}, with nDTW falling even below \textit{w/o Both}: without predicted flights, the initial selection more often deviates from the instruction, and the return flights needed to correct it lengthen the trajectory.
Removing Backtracking has a smaller effect on SR ($-$0.4) but causes the largest increase in NE (+3.3) and even a longer computation time (Figure~\ref{fig:cost}).
This suggests that an uncorrected selection leaves the UAV at a wrong position, from which later segments require longer flights that end farther from the goal.
These results show that both components contribute to the overall performance.

\begin{table}[!t]
    \caption{Ablation of the judge inputs for Foresight (FS) and Backtracking (BT). ``Image'' replaces the flight video with static images. Subscripts denote differences from \methodname{} (Video/Video); red indicates worse and blue indicates better.}
    \label{tab:ablation-judge-input}
    \begin{center}
    \small
    \setlength{\tabcolsep}{2.0pt}\setlength{\dltw}{1.8em}
    \begin{tabular*}{\linewidth}{@{\extracolsep{\fill}}ccrrrr@{}}
      \toprule
      FS & BT & \hd{SR $\uparrow$} & \hd{OSR $\uparrow$} & \hd{nDTW $\uparrow$} & \hd{NE $\downarrow$} \\
      \midrule
      Image & Image & 14.4\dlt{$-$2.3} & \textbf{41.0}\dltp{+1.3} &  7.5\dlt{$-$3.5} & 111.7\dlt{+12.8} \\
      Image & Video & 15.7\dlt{$-$1.0} & 35.9\dlt{$-$3.8} &  9.8\dlt{$-$1.2} & 101.1\dlt{+2.2} \\
      Video & Image & 15.3\dlt{$-$1.4} & 38.3\dlt{$-$1.4}         & 10.2\dlt{$-$0.8} & 100.5\dlt{+1.6} \\
      \midrule
      Video & Video & \textbf{16.7}\nodlt & 39.7\nodlt & \textbf{11.0}\nodlt & \textbf{98.9}\nodlt \\
      \bottomrule
    \end{tabular*}
    \end{center}
\end{table}

\paragraph{Effect of flight videos for the judges.}
To examine whether flight videos help the judges, we replace the video input of each judge with images (Table~\ref{tab:ablation-judge-input}).
For Foresight (``FS''), ``Image'' scores each candidate from the current observation and its location information without predicting a flight video; for Backtracking (``BT''), it evaluates the flight only from the observations at departure and on arrival.
Replacing the video of either judge degrades SR, nDTW, and NE, and using videos for both judges performs best on these metrics.
Although using images for both judges (the image-only variant) achieves the highest OSR (+1.3), it also has by far the lowest nDTW ($-$3.5) and the highest NE (+12.8), suggesting that its trajectories pass near the goal but largely deviate from the instructed route.
These results suggest that flight videos are effective for both judges in assessing whether a flight follows the instructed movement, which static images cannot capture.

\begin{table}[!t]
    \caption{Effect of the judge MLLM used for both $J^{\mathrm F}$ and $J^{\mathrm B}$. ``None'' uses neither judge (\textit{w/o Both}). Subscripts denote differences from ``None''; blue indicates better and red indicates worse. Gemini 3.1 Pro is the default.}
    \label{tab:ablation-judge-model}
    \begin{center}
    \small
    \setlength{\tabcolsep}{2.0pt}
    \begin{tabular*}{\linewidth}{@{\extracolsep{\fill}}lrrrr@{}}
        \toprule
        Judge & \hd{SR $\uparrow$} & \hd{OSR $\uparrow$} & \hd{nDTW $\uparrow$} & \hd{NE $\downarrow$} \\
        \midrule
        None (w/o Both) & 14.3\nodlt & 33.9\nodlt & 10.6\nodlt & 100.9\nodlt \\
        \midrule
        Gemma 4 26B A4B & 14.8\dltp{+0.5} & 38.1\dltp{+4.2} & 10.6\dltz{$\pm$0.0} & 104.8\dlt{+3.9} \\
        Qwen 3.8 27B    & 15.3\dltp{+1.0} & 38.7\dltp{+4.8} & \textbf{11.0}\dltp{+0.4} & \textbf{92.9}\dltp{$-$8.0} \\
        Gemini 3.1 Pro  & \textbf{16.7}\dltp{+2.4} & \textbf{39.7}\dltp{+5.8} & \textbf{11.0}\dltp{+0.4} & 98.9\dltp{$-$2.0} \\
        \bottomrule
    \end{tabular*}
    \end{center}
\end{table}

\paragraph{Effect of the judge MLLM.}
Table~\ref{tab:ablation-judge-model} compares different MLLMs used for both judges, $J^{\mathrm F}$ and $J^{\mathrm B}$.
All judges, including the open-weight Gemma 4 26B A4B~\citep{gemma4} and Qwen 3.8 27B, improve SR and OSR over \textit{w/o Both}, indicating that the benefit of Foresight and Backtracking does not depend on a specific model.
Among them, Gemini 3.1 Pro achieves the highest SR and OSR, and we therefore use it as the default judge.

\begin{figure*}[!t]
  \centering
  \includegraphics[width=\linewidth]{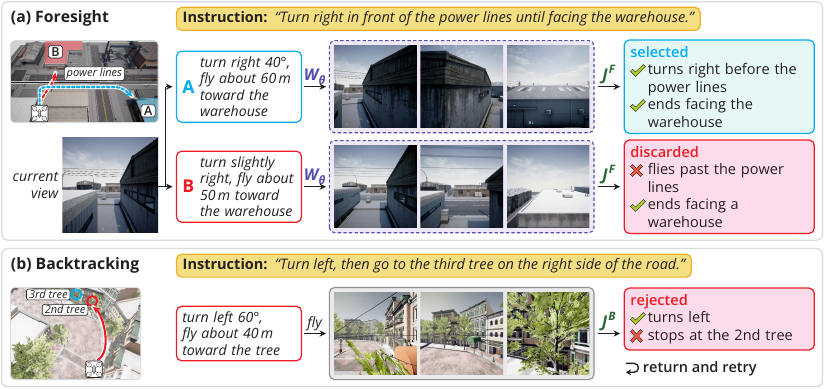}
  \caption{Qualitative examples.
(a) Foresight: the predicted flights reveal what the destinations alone do not. Both end facing a warehouse, but only the one toward A turns right before the power lines as instructed, so $J^{\mathrm F}$ selects A.
(b) Backtracking: the executed flight turns left but stops at the second tree instead of the third. $J^{\mathrm B}$ detects this error from the observed flight, and the UAV returns to the previous decision point to try the other candidate.}
  \label{fig:qualitative}
\end{figure*}

\paragraph{Qualitative examples.}
Figure~\ref{fig:qualitative} shows examples of Foresight and Backtracking.
In Figure~\ref{fig:qualitative}(a), the UAV is instructed to turn right in front of the power lines until it faces the warehouse.
Both candidates A and B lie to the right and end facing a warehouse, so they cannot be distinguished from the current view or the destinations alone.
The predicted flights reveal the difference: only the flight toward A turns before the power lines, whereas the flight toward B passes beyond them, allowing $J^{\mathrm F}$ to correctly select A.
In Figure~\ref{fig:qualitative}(b), the UAV is instructed to turn left and go to the third tree on the right side of the road, but it stops at the second tree.
The arrival view alone does not reveal this error, since it shows a tree on the right side of the road as instructed. However, the observed flight shows that the UAV stopped after passing only one tree, so $J^{\mathrm B}$ rejects the selection and the UAV returns to its previous decision point.
In both cases, whether the instruction is followed is determined by the flight itself rather than by its endpoints.

\paragraph{Computational cost.}
Foresight and Backtracking increase computation through video prediction, MLLM evaluation, and return flights.
To examine whether this increase is justified, we compare \methodname{} with \textit{Visit-All}, an exhaustive strategy that visits every candidate: for each segment, it flies to every narrowed candidate and back, evaluates each observed flight with $J^{\mathrm B}$, and finally flies to the best-scored candidate.
Figure~\ref{fig:cost} plots SR against the computation time per episode, including flight time.
\methodname{} increases the time by only $\times$1.15 over \textit{w/o Both} while improving SR by 2.4 points, whereas Visit-All gains only a further 1.0 point at $\times$1.56 the time of \methodname{}.
Compared with the ablated variants, \methodname{} takes slightly longer than \textit{w/o FS} but is even faster than \textit{w/o BT} despite its return flights, as Backtracking corrects incorrect selections early.
Overall, these results indicate that \methodname{} offers a favorable trade-off between cost and performance.

\section{Conclusion}

We presented \methodname{}, a zero-shot hierarchical framework for Aerial VLN that assesses flights against the current instruction segment both before and after execution: Foresight selects the target by comparing flights predicted by a video world model, and Backtracking verifies the observed flight and retries with an alternative candidate when it is inconsistent.
Experiments on AerialVLN-S and AerialVLN-Fine showed that \methodname{} outperforms baselines in success rate, that Foresight and Backtracking both contribute to the performance, and that \methodname{} achieves success rates close to those of visiting every candidate at a much lower cost.

\paragraph{Limitations and future directions.}
\methodname{} requires additional computation for video prediction, MLLM judgment, and return flights.
In addition, its flights toward landmark locations can deviate from the finer shape of the reference path, as reflected in the lower nDTW on AerialVLN-Fine.
Future work could integrate the world model and judges into the navigation model to reduce cost, and coordinate the high-level planner and the low-level controller more closely to follow the instructed path more faithfully.

\section*{LLM Usage Statement}
We used Claude (Anthropic) to assist with writing, including drafting text from the authors' notes, translation, and polishing.
Claude was also used for literature search, for discussing research ideas and experimental design, and for generating draft figure layouts, which the authors then redrew.
We used Codex (OpenAI) to assist with implementing and debugging code for experiments and analysis.
The authors reviewed and revised all generated text and code, verified all cited references against the original papers, and take full responsibility for the content of this paper.

\section*{Acknowledgements}
This research was conducted by AIST and Institute of Science Tokyo under FRONTia, a Japanese national program led by the Ministry of Economy, Trade and Industry of Japan (METI) and the New Energy and Industrial Technology Development Organization (NEDO), aimed at developing a domestic multimodal foundation model for AI robots and physical AI.
This study was carried out using the TSUBAME4.0 supercomputer at Institute of Science Tokyo.
We used ABCI 3.0 provided by AIST and AIST Solutions with support from ``ABCI 3.0 Development Acceleration Use''.

{
    \small
    \bibliographystyle{ieeenat_fullname}
    \bibliography{main}
}

\end{document}